# MSAF-NeXt: A Unified Multi-Scale Feature Fusion Framework for Facial Emotion Recognition Across Benchmark and Autism-Related Datasets

Zineb Bougriche[a,b], Amine Bohi[b], Michał Tomaszewski[a]

[a]Opole University of Technology, Department of Artificial Intelligence, Faculty of Computer Science, Opole, Poland;

[b]CESI, CESI LINEACT, Dijon, France

## ABSTRACT

Facial Emotion Recognition (FER) is fundamental in computer vision, with applications in human–computer interaction, healthcare, and assistive technologies. Despite significant progress, FER remains challenging due to pose, illumination, occlusions, and subtle expression dynamics. In this paper, we propose MSAF-NeXt, a unified framework that integrates spatial alignment, hierarchical feature fusion, and lightweight attention within a ConvNeXt backbone to improve robustness in facial emotion recognition. Specifically, it combines a Spatial Transformer Network (STN) for facial alignment, an Efficient Channel Attention (ECA) module for feature refinement, and a Multi-Scale Attention Fusion (MSAF) strategy to fuse complementary semantic representations from multiple feature scales. Evaluated on FER2013 and through transfer learning on FERAC, a challenging autism-related FER dataset with limited, noisy, and highly imbalanced data, MSAF-NeXt achieves competitive benchmark performance and consistently improves after transfer learning, demonstrating robustness and adaptability across both standard and domain-specific scenarios.

## 1. INTRODUCTION

Facial expressions convey rich emotional and social information, making Automatic Facial Emotion Recognition (FER) a key research area with applications in healthcare, driver fatigue detection, human–computer interaction, and assistive technologies [1–2]. Early FER methods relied on handcrafted geometric or appearance-based features [3–6] classified via SVM, kNN, or MLP, but the separation of feature extraction from classification limits their capacity for learning complex discriminative patterns. Deep learning introduced end-to-end frameworks that jointly optimize feature extraction and classification [32–33]. CNNs and RNNs demonstrated strong FER performance, while transformer-based architectures further improved results through self-attention over global context [7–9]. Despite these advances, robust FER in unconstrained environments remains challenging. A key open problem is the effective integration of multi-scale representations, where intermediate features preserve fine-grained spatial details while deeper layers encode richer semantic information. Efficiently combining these complementary representations is essential for distinguishing subtle facial expressions under real-world conditions. To address this challenge, we propose MSAF-NeXt, a unified framework that integrates spatial alignment, hierarchical feature fusion, and lightweight attention within a ConvNeXt backbone. By combining a Spatial Transformer Network (STN) for facial alignment, multi-scale feature integration, and Efficient Channel Attention (ECA) for feature refinement, the framework enhances discriminative representation learning while maintaining a simple and efficient architectural design. We evaluate the proposed framework on FER2013 [11] and assess its generalization through transfer learning on FERAC [12], a challenging autism-related FER dataset. The contributions of this work are as follows:

- We propose a unified FER framework that integrates spatial alignment, multi-scale feature fusion, and lightweight attention within a ConvNeXt backbone to improve robustness in facial emotion recognition.
- We validate the proposed framework through extensive experiments on FER2013 and demonstrate its transferability to the challenging FERAC autism-related dataset.
- We provide an ablation analysis to quantify the contribution of each framework component to the overall performance of the proposed model.

# 2. RELATED WORK

## 2.1 Deep Learning Approaches for Facial Emotion Recognition

CNNs have driven recent progress in FER by learning hierarchical facial representations directly from data [13]. Early models based on GoogleNet and ResNet established clear gains over handcrafted methods [14, 15], while later architectures introduced attention mechanisms to better handle occlusions, pose variations, and illumination changes. Deep-Emotion [16] emphasized salient facial regions, whereas Residual Masking Network [17] suppressed irrelevant features; subsequent channel and attention-guided methods further improved discrimination [18]. Lightweight models based on MobileNetV2 and EfficientNet improved efficiency but often at the cost of rich multi-scale representations. Despite noisy labels, low resolution, and grayscale imagery, FER2013 remains the standard benchmark [11, 19], although strong benchmark results do not necessarily ensure real-world robustness under dataset bias and domain shift [13, 20]. More recently, transformer-based models such as ViT and Swin Transformer demonstrated strong contextual modeling through self-attention [7, 9, 21], but their dependence on large-scale data and computational resources limits their effectiveness in noisy or small-scale FER settings.

## 2.2 Facial Emotion Recognition in Autism-Related Contexts

FER in autistic individuals is particularly challenging, as facial expressions may be subtler, atypical, or less frequent than those represented in standard benchmark datasets [22], thereby reducing the generalizability of conventional models. Recent work has begun addressing this gap through dedicated datasets and specialized approaches. Sousa et al. [23] introduced CALMED, a multimodal dataset for emotion detection in autistic children. Afrin et al. [12] proposed a hybrid deep learning approach showing that domain-specific modeling improves recognition. Radočaj and Martinović [24] confirmed architecture choice is critical in this setting, and prior work [25] showed modern CNNs achieve promising results while leaving room for improvement. Scarcity of data, class imbalance, and heterogeneity make transfer learning from larger benchmarks particularly relevant. These challenges motivate MSAF-NeXt, which combines robust feature extraction, multi-scale representation, and domain adaptability within a ConvNeXt backbone.

# 3. METHODOLOGY

## 3.1 Overview of the Proposed Framework

We present MSAF-NeXt, a unified framework that integrates (i) a Spatial Transformer Network for geometric normalization, (ii) a ConvNeXt backbone for hierarchical feature extraction, and (iii) a Multi-Scale Attention Fusion (MSAF) module for integrating complementary semantic representations from the backbone's last two stages. Figure 1 illustrates the architecture (Tiny variant; Small and Base share the same design, differing in depth and feature dimensionality). Given input $\mathrm{I} \in \mathbb{R}^{H \times W \times C}$, where $H$ and $W$ denote the spatial dimensions and $C$ represents the number of channels, the STN produces a geometrically normalized image, which is resized to $224 \times 224$ for the pretrained ConvNeXt backbone (grayscale channels are replicated to three). A $4 \times 4$ patch embedding with stride 4 reduces spatial resolution while projecting to a higher-dimensional feature space. Deep features from the last two backbone stages are then fused with attention refinement before classification.

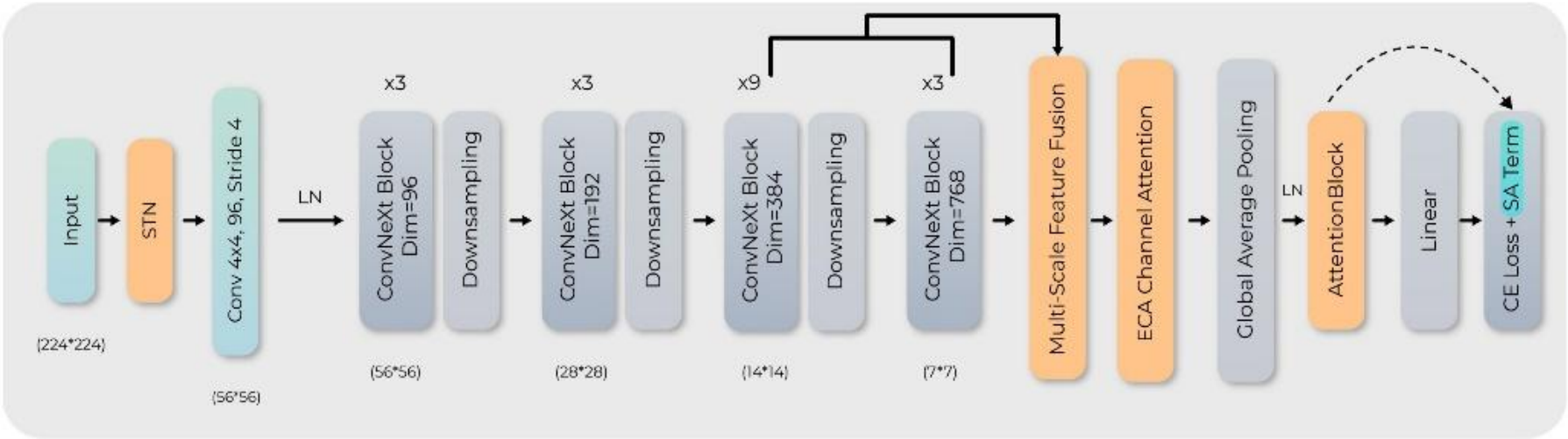

Figure 1. Overall framework of the proposed MSAF-NeXt.

## 3.2 Spatial Alignment via STN

To improve robustness to spatial variations in facial expressions, we incorporate a Spatial Transformer Network (STN) [26], a differentiable module that learns spatial transformations in a data-driven manner. As illustrated in Figure 2, the STN consists of a localization network (lightweight convolutions followed by fully connected layers) that regresses an affine transformation matrix $\boldsymbol{\theta} \in \mathbb{R}^{2 \times 3}$, together with a grid generator and a sampler that produces the aligned image. The transformed image I′ is obtained as: $I' = T_{\theta}(I)$ . This alignment compensates for translation, rotation, and scale variations commonly encountered in unconstrained facial images, enabling more consistent feature extraction by the subsequent backbone. The affine transformation is initialized to the identity mapping to encourage meaningful spatial adaptation.

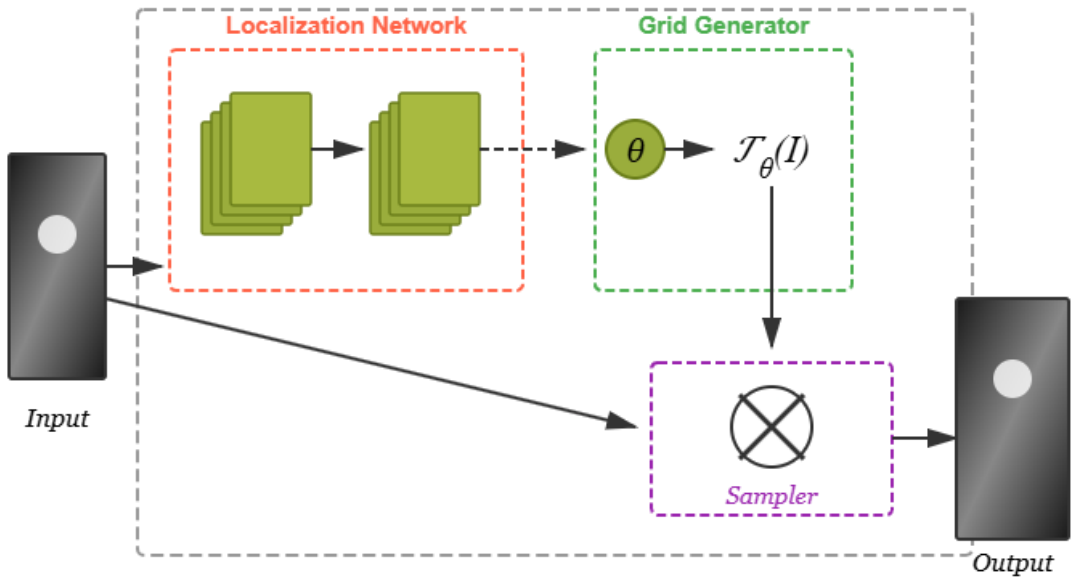

Figure 2. Overview of the Spatial Transformer Network.

## 3.3 ConvNeXt Backbone for Feature Extraction

ConvNeXt [10] is adopted as the backbone for hierarchical feature extraction due to its strong representation capability and stable optimization. It combines modern design principles inspired by Vision Transformers with the efficiency of CNNs. Large-kernel depthwise convolutions capture richer spatial context, the inverted bottleneck enhances feature representation, and GELU with Layer Normalization improves optimization compared with ReLU and Batch Normalization. The architecture consists of four stages that progressively reduce spatial resolution while increasing feature dimensionality, enabling representations from low-level spatial details to high-level semantics. In our framework, features from the last two stages are exploited for the multi-scale fusion strategy described in the next subsection, allowing the integration of complementary semantic information for facial emotion recognition. Available ConvNeXt variants are:

| | | |
| --- | --- | --- |
| **Tiny** | $C$ = (96, 192, 384, 768) | $B$ = (3, 3, 9, 3) |
| **Small** | $C$ = (96, 192, 384, 768) | $B$ = (3, 3, 27, 3) |
| **Base** | $C$ = (128, 256, 512, 1024) | $B$ = (3, 3, 27, 3) |
| **Large** | $C$ = (192, 384, 768, 1536) | $B$ = (3, 3, 27, 3) |
| **XLarge** | $C$ = (256, 512, 1024, 2048) | $B$ = (3, 3, 27, 3) |

## 3.4 Multi-Scale Attention Fusion

Features are extracted from the last two stages of the backbone, where $F_2 \in \mathbb{R}^{14 \times 14 \times 384}$ preserves rich spatial details alongside mid-level semantics, and $F_3 \in \mathbb{R}^{7 \times 7 \times 768}$ encodes deeper, more abstract semantic information. These stages provide complementary semantic representations while maintaining a favorable balance between discriminative capability and computational complexity. By fusing these complementary representations, the model jointly leverages fine-grained spatial cues and high-level semantics, improving its ability to capture subtle emotional patterns. The overall Multi-Scale Attention Fusion module and its channel attention mechanism are illustrated in Figures 3 and 4, respectively.

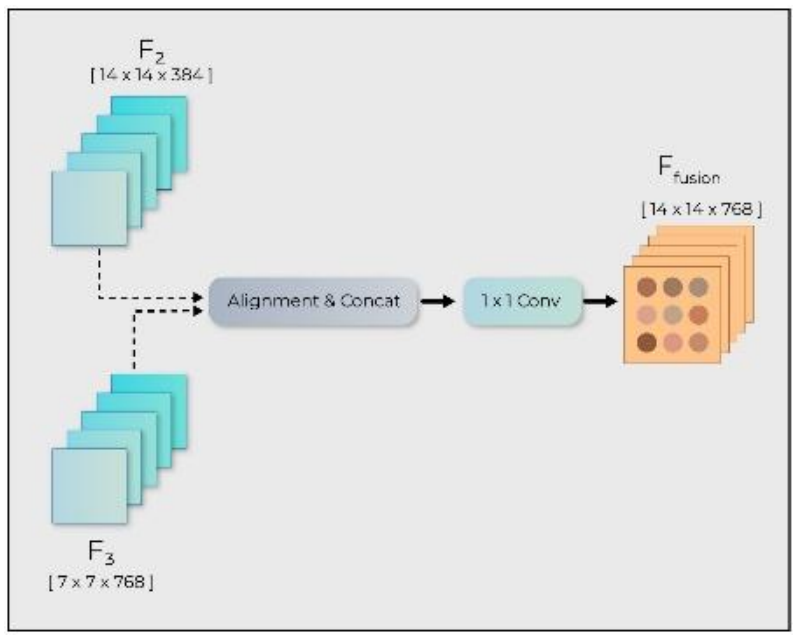

Figure 3. Overview of the Multi-Scale Fusion Strategy.

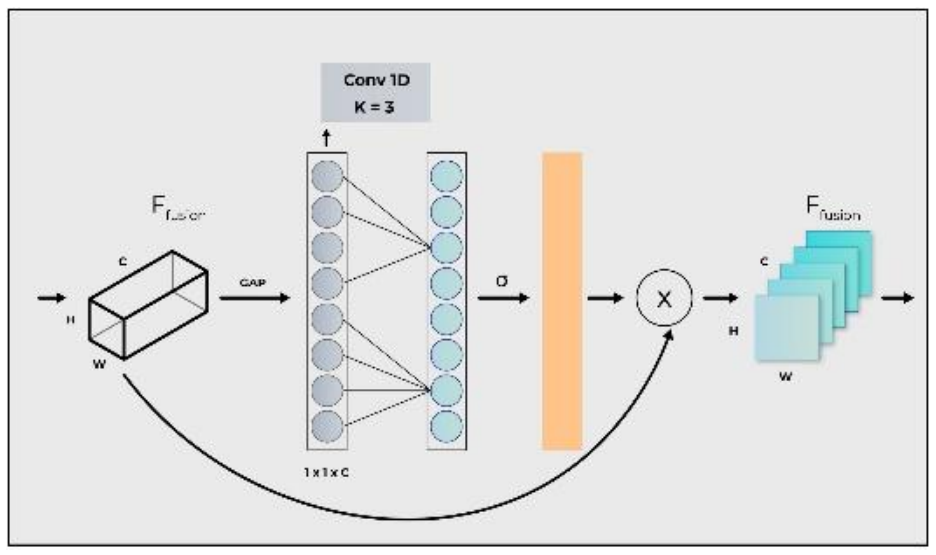

Figure 4. Efficient Channel Attention module.

### 3.4.1 Feature Alignment and Channel Unification

Since $F_2$ and $F_3$ differ in both channel dimensionality and spatial resolution, feature alignment is performed before fusion.

**Channel alignment:** $\widetilde{F_2} = Conv_{1 \times 1}(F_2)$. A 1 × 1 convolution projects $F_2$ from 384 to 768 channels (Tiny variant), matching the dimensionality of $F_3$ while preserving spatial resolution. At each spatial location, the projection learns weighted combinations of the input channels, generating richer intermediate representations without altering spatial information. Rather than compressing $F_3$, we project $F_2$ to the higher-dimensional feature space to preserve the stronger semantic information contained in the deeper features while enabling effective feature fusion.

**Spatial alignment:** $\widetilde{F_3} = Upsample(F_3)$. Bilinear interpolation upsamples $F_3$ from 7 × 7 to 14 × 14, matching the spatial resolution of $F_2$ and enabling feature integration across different depths while preserving spatial relationships. Upsampling is preferred over downsampling $F_2$ because reducing its resolution would discard fine-grained spatial information, whereas bilinear interpolation provides a smooth, parameter-free alignment without introducing additional computational complexity.

### 3.4.2 Feature Fusion

After alignment, the feature maps are concatenated along the channel dimension: $F_{concat} = [\widetilde{F_2} || \widetilde{F_3}]$ resulting in a fused feature map of size 14 × 14 × 1536. To integrate complementary information and reduce redundancy, a fusion function is applied: $F_{fusion} = \phi(F_{concat})$ where $\phi(\cdot)$ consists of a 1 × 1 convolution followed by batch normalization and ReLU activation. This operation compresses the fused features to 768 channels while preserving the most informative cues from both scales.

### 3.4.3 Channel Attention via ECA

To further emphasize discriminative feature responses, an Efficient Channel Attention (ECA) module [29] performs channel-wise reweighting. Attention weights are computed as: $w = \sigma(Conv1D(GAP(F_{fusion})))$ and the refined feature map is obtained as: $F_{eca} = w \odot F_{fusion}$. This mechanism adaptively enhances informative channels while suppressing less relevant ones, enabling the model to focus on key facial regions such as the eyes, mouth, and eyebrows that are important for recognizing subtle expressions.

### 3.4.4 Attention-Based Feature Refinement

The refined feature map $F_{eca}$ is globally pooled to obtain a compact feature representation: $z = GAP(F_{eca})$ This representation is then refined using a feature-level attention module: $z' = \mathcal{A}(z)$ where $\mathcal{A}(\cdot)$ adaptively reweights channel-wise features according to their relevance. By emphasizing discriminative information and suppressing redundancy, this attention mechanism reduces sensitivity to irrelevant patterns and produces a more robust representation for final facial emotion classification.

## 3.5 Classification Head

The refined feature vector $z'$ is passed through a fully connected layer to generate class logits. Predicted class probabilities are then obtained using the softmax function: $\hat{y} = Softmax(W_c z')$ where $W_c$ represents the classification layer weights and $\hat{y}$ denotes the predicted probability distribution over facial expression classes.

## 3.6 Loss Function

The model is optimized using a composite loss function: $\mathcal{L} = \mathcal{L}_{CE} + \alpha \mathcal{L}_{SA}$ where $\mathcal{L}_{CE}$ denotes the cross-entropy classification loss, $\mathcal{L}_{SA} = \mathbb{E}[|h|]$ is a sparsity-aware regularization term applied to attention activations, and $\alpha$ controls its contribution. By encouraging selective attention responses, $\mathcal{L}_{SA}$ suppresses less informative activations, reduces noise, and improves the discriminative quality of the learned representations.

# 4. EXPERIMENTS AND RESULTS

## 4.1 Datasets

Experiments are conducted on two facial emotion recognition datasets: FER2013 [11] for benchmark training and evaluation, and FERAC [12] to assess transferability through fine-tuning in a more challenging domain. FER2013 contains 35,887 grayscale facial images of size 48 × 48, annotated into seven emotion classes: Angry, Disgust, Fear, Happy, Sad, Surprise, and Neutral, using the standard training, validation, and test split. FERAC [12], derived from the Autistic Children Emotions dataset [27], was refined by removing duplicate and ambiguous samples and reorganized into four categories: natural, fear, joy, and anger. For our experiments, the training set was further divided into 492 training and 123 validation images 80/20 split, while 155 images were retained for testing. Due to its limited size and class imbalance, FERAC serves as a challenging benchmark for evaluating model transferability. Table 1 summarizes the dataset composition.

Table 1. Summary of dataset composition.

| Dataset | Train | Val | Test | Classes |
| --- | --- | --- | --- | --- |
| FER2013 | 28,709 | 3,589 | 3,589 | 7 |
| FERAC | 492 | 123 | 155 | 4 |

## 4.2 Training Configuration

All experiments used the AdamW optimizer. The ConvNeXt backbone was initialized with pretrained ImageNet weights, while the STN, fusion, and attention modules were randomly initialized. For FER2013, the network was trained end-to-end using learning rates from $10^{-3}$ to $10^{-5}$, with linear warm-up, cosine annealing, mixed-precision training (AMP), and exponential moving average (EMA). Training augmentation included random resized cropping, horizontal flipping, slight rotations, color jittering, and normalization. Weighted random sampling was applied to address class imbalance in FERAC.

For transfer learning, FER2013 pretrained weights initialized the model and the classifier head was replaced for the target classes. Most backbone layers were frozen, while only the final ConvNeXt stage and classification head were fine-tuned using lower learning rates.

## 4.3 Results and Discussion

**4.3.1 Ablation Study on FER2013:** To evaluate the contribution of each component, an ablation study was conducted on FER2013 using MSAF-NeXt-Tiny. Starting from the ConvNeXt-Tiny baseline (71.99%), STN improves accuracy to 72.46% (+0.47 pp), showing the benefit of spatial alignment. Multi-Scale Fusion (MSF) provides the largest gain, reaching 73.14% (+0.68 pp), highlighting the value of combining hierarchical features. ECA further improves performance to 73.26% (+0.12 pp) through channel-wise recalibration, while attention refinement with sparsity regularization achieves the best result of 73.47% (+0.21 pp). Overall, the complete MSAF-NeXt-Tiny model improves the baseline by 1.48 percentage points, demonstrating that each proposed component contributes positively to facial emotion recognition performance.

Table 2. Ablation study on FER2013 using the MSAF-NeXt-Tiny variant. Accuracy is reported as a percentage (%).

| Model | Accuracy (%) |
| --- | --- |
| ConvNeXt-Tiny | 71.99 |
| ConvNeXt-Tiny + STN | 72.46 |
| ConvNeXt-Tiny + STN + MSF | 73.14 |
| ConvNeXt-Tiny + STN + MSF + ECA | 73.26 |
| MSAF-NeXt-Tiny (Full Model) | **73.47** |

**4.3.2 Comparison with State-of-the-Art on FER2013:** As shown in Table 3, MSAF-NeXt demonstrates consistent scaling across model variants, improving from 73.47% (Tiny) to 74.18% (Small) and 74.85% (Base), confirming the effectiveness of the proposed multi-scale fusion strategy. The Tiny variant already outperforms classical CNN baselines such as ResNet50 (73.20%) and VGG (73.28%), while the Base model exceeds several recent attention-based CNN approaches, including SE-Net50 and Residual Masking Network. In contrast, transformer-based and hybrid methods such as ViT-B and MFSC achieve higher accuracy, benefiting from larger-scale pretraining and more expressive architectures. Nevertheless, MSAF-NeXt achieves competitive performance with only lightweight additional modules within a fully convolutional attention-enhanced framework. Overall, these results confirm that MSAF-NeXt consistently improves over classical CNNs and remains competitive with more complex modern architectures while preserving architectural efficiency.

Table 3. Comparative Evaluation of the Proposed MSAF-NeXt and Existing Methods on FER2013. Accuracy is reported as a percentage (%).

| Model | Accuracy (%) |
|---|---|
| GoogleNet [14] | 65.20 |
| Deep Emotion [16] | 70.02 |
| Inception [19] | 71.60 |
| Ad-Corre [28] | 72.03 |
| SE-Net50 [29] | 72.50 |
| ResNet50 [15] | 73.20 |
| VGG [15] | 73.28 |
| **MSAF-NeXt Tiny** | **73.47** |
| Residual Masking Network [17] | 74.14 |
| **MSAF-NeXt Small** | **74.18** |
| LHC-NetC [18] | 74.28 |
| LHC-Net [18] | 74.42 |
| **MSAF-NeXt Base** | **74.85** |
| ViT-B [9] | 76.10 |
| MFSC [30] | 76.21 |

**4.3.3 Evaluation on FERAC and Transfer Learning Analysis:** First, we evaluated MSAF-NeXt on FERAC without fine-tuning, alongside classical CNNs, ConvNeXt baselines, and transformer-based models. As shown in Table 4, most methods experience performance degradation due to the limited size, class imbalance, and domain shift of FERAC. These factors, combined with variability in expression intensity and label ambiguity, make the dataset particularly challenging.

Despite this, MSAF-NeXt consistently outperforms all compared methods, with the Base variant achieving 83.23%, surpassing Swin (80.00%) and all ConvNeXt baselines. This confirms that multi-scale feature fusion and attention-based refinement improve discriminative capability even under strong domain shift.

Table 4. Comparison of different models on the FERAC dataset without fine-tuning. All metrics are reported in (%).

| Models | Precision | Recall | F1-score | Accuracy |
|---|---|---|---|---|
| InceptionResNetV2 [24] | 65.32 | 71.61 | 67.74 | 71.61 |
| InceptionV3 [24] | 68.02 | 72.90 | 68.68 | 72.90 |
| MobileNet+EfficientBO [12] | 59.00 | 51.00 | 53.00 | 73.00 |
| DenseNet201 [24] | 67.55 | 73.55 | 70.07 | 73.55 |
| ResNet152V2 [24] | 73.28 | 74.84 | 70.48 | 74.84 |
| MobileNetV2+DenseNet121 [12] | 60.00 | 57.00 | 56.00 | 75.00 |
| DeiT [24] | 73.47 | 74.84 | 73.95 | 74.84 |
| CvT [24] | 75.25 | 76.13 | 73.00 | 76.13 |
| ViT [24] | 72.72 | 76.13 | 73.41 | 76.13 |
| Swin [24] | 79.03 | 80.00 | 78.89 | 80.00 |
| ConvNeXt Tiny | 59.72 | 61.61 | 59.05 | 74.84 |
| ConvNeXt Small | 64.95 | 55.32 | 56.85 | 77.42 |
| ConvNeXt Base | 66.02 | 59.87 | 59.88 | 79.35 |
| MSAF-NeXt Tiny | 76.19 | 64.64 | 68.56 | **81.94** |
| MSAF-NeXt Small | 77.74 | 62.05 | 65.03 | **82.58** |
| MSAF-NeXt Base | 72.90 | 68.82 | 70.27 | **83.23** |

Table 5. Performance comparison of different models on FERAC after fine tuning on FER2013. All metrics are reported in (%).

| Models | Precision | Recall | F1-score | Accuracy |
|---|---|---|---|---|
| ViT Tiny | 64.58 | 65.87 | 64.76 | 78.06 |
| ViT Small | 70.86 | 73.45 | 71.99 | 83.23 |
| ViT Base | 70.86 | 73.45 | 71.99 | 83.23 |
| Swin Tiny | 68.59 | 69.15 | 68.71 | 82.58 |
| Swin Small | 67.69 | 67.94 | 67.62 | 80.65 |
| Swin Base | 67.67 | 61.13 | 63.39 | 79.35 |
| DeiT Tiny | 69.62 | 61.58 | 64.03 | 81.29 |
| DeiT Small | 59.62 | 62.08 | 59.99 | 76.77 |
| DeiT Base | 62.70 | 61.97 | 62.14 | 80.00 |
| MSAF-NeXt Tiny | 64.36 | 64.40 | 63.49 | 82.58 |
| MSAF-NeXt Small | **71.92** | 72.89 | **72.12** | **83.87** |
| MSAF-NeXt Base | **80.86** | **74.57** | **76.09** | **87.74** |

After transfer learning from FER2013, all architectures show improved performance, as reported in Table 5, confirming the benefit of knowledge transfer from large-scale to small-scale datasets. The noticeable gap between Accuracy and F1-score is primarily due to the class imbalance in the FERAC dataset. While Accuracy is influenced by the majority classes, the F1-score provides a more balanced evaluation by accounting for both precision and recall across all classes, making it a more conservative performance measure for imbalanced datasets. Despite this discrepancy, MSAF-NeXt consistently improves both metrics across all model variants, demonstrating robust performance under class imbalance. MSAF-NeXt benefits most from this setting, with the Base model reaching 87.74%, outperforming all transformer-based methods, including ViT Base (83.23%) and Swin Base (79.35%). This improvement highlights the effectiveness of the proposed

Multi-Scale Attention Fusion strategy in learning transferable representations that better capture subtle and less pronounced facial expressions. In contrast, transformer-based models show more limited gains under data-scarce fine-tuning, whereas MSAF-NeXt demonstrates consistent and substantial improvements across all variants. Overall, the results confirm that MSAF-NeXt achieves strong generalization under domain shift and superior adaptability under transfer learning, making it effective for challenging FER scenarios such as FERAC.

## 5. CONCLUSION AND FUTURE WORK

In this paper, we introduced MSAF-NeXt, a unified framework for facial emotion recognition that integrates spatial alignment, hierarchical feature fusion, and lightweight attention within a ConvNeXt backbone. By combining complementary multi-scale representations with lightweight feature refinement, the resulting model enhances discriminative feature learning while maintaining a simple and efficient architectural design. Experimental results on FER2013 demonstrate competitive performance, and the ablation study confirms the contribution of each framework component. Furthermore, transfer learning on FERAC demonstrates strong cross-domain generalization, with the Base variant achieving 87.74% accuracy and outperforming transformer-based models under limited and imbalanced data conditions. Future work will explore adaptive feature fusion strategies, hybrid convolution–transformer frameworks, and evaluation on additional low-resource and real-world FER datasets.

## ACKNOWLEDGEMENTS

The research presented in this article was funded by Opole University of Technology through the ALFA competition (Grant No. [281/25])